\documentclass[11pt,letterpaper]{article}
\usepackage[margin=0.94in,headheight=14pt,headsep=15pt,footskip=26pt]{geometry}
\usepackage{microtype,amsmath,amssymb,graphicx,booktabs,array}
\usepackage{newtxtext,newtxmath}
\usepackage{xcolor,caption,titlesec,fancyhdr}
\usepackage[round,authoryear]{natbib}
\usepackage{xurl,hyperref}
\definecolor{ink}{HTML}{172D40}
\definecolor{teal}{HTML}{006E68}
\definecolor{muted}{HTML}{466175}
\hypersetup{colorlinks=true,citecolor=teal,linkcolor=teal,urlcolor=teal,
  pdftitle={MurdokuBench: Interactive Multimodal Reasoning with Verifiable Solutions},
  pdfauthor={Kefei Yan, Ziyi Yang, Hanlong Liu},
  pdfsubject={Evaluation of multimodal agents on interactive logic puzzles},
  pdfkeywords={MurdokuBench, visual reasoning, interactive evaluation, solution preservation}}
\titleformat{\section}{\large\sffamily\bfseries\color{ink}}{\textcolor{teal}{\thesection}}{.65em}{}
\titleformat{\subsection}{\normalsize\sffamily\bfseries\color{ink}}{\thesubsection}{.65em}{}
\titlespacing*{\section}{0pt}{13pt plus 2pt}{5pt}
\titlespacing*{\subsection}{0pt}{9pt plus 2pt}{3pt}
\newcommand{\pstar}{\ensuremath{P^{*}}}
\newcommand{\lead}[1]{\par\noindent\textbf{#1}\enspace}
\newcommand{\wtab}[1]{\begin{tabular*}{\linewidth}{@{\extracolsep{\fill}}#1@{}}}
\newcommand{\etag}{\end{tabular*}}
\begin{document}
\thispagestyle{plain}
\begin{center}
  {\LARGE\bfseries\color{ink}MurdokuBench: Interactive Multimodal Reasoning\\[3pt]
  with Verifiable Solutions\par}
  \vspace{9pt}
  {\large Kefei Yan\textsuperscript{*}\qquad Ziyi Yang\textsuperscript{*}\qquad Hanlong Liu\textsuperscript{*}\par}
  \vspace{4pt}
  Georgia Institute of Technology\\[2pt]
  {\small\color{muted}\textsuperscript{*}Equal contribution\qquad \{kyan66, zyang421, hliu747\}@gatech.edu\qquad December 2026}
\end{center}

\begin{abstract}
\looseness=-1
Can an agent solve the same logic puzzle from a floor plan and from a written description of it? MurdokuBench pairs these views on 1,000 puzzles and includes 60 larger text puzzles. Agents can inspect and edit the board and run code. They must place every person correctly and identify the culprit. Three models solved 98.1--98.7\% of the paired puzzles in a text interface and 47.3--71.0\% in a screenshot interface. On 160 medium and hard puzzles, adding an accurate description to the first screenshot raised solve rates by 33--59 percentage points. Adding the model's own transcription changed solve rates by $+3.75$ points for Qwen3.8 and $-2.50$ for Qwen4. Both 95\% paired intervals included zero. In a retrospective audit, a solver checked whether each transcribed board still had the same unique solution. Relative to the original screenshot runs, Qwen3.8 solved 18 more puzzles when its transcription preserved the original solution and 12 fewer when it did not. For Qwen4 the differences were $+9$ and $-13$. When no usable board could be built, we reused the screenshot result. Qwen3.8 showed a similar split against padding of comparable length.
\end{abstract}

\section{Introduction}
\begin{figure}[ht]
\centering
\includegraphics[width=.96\linewidth]{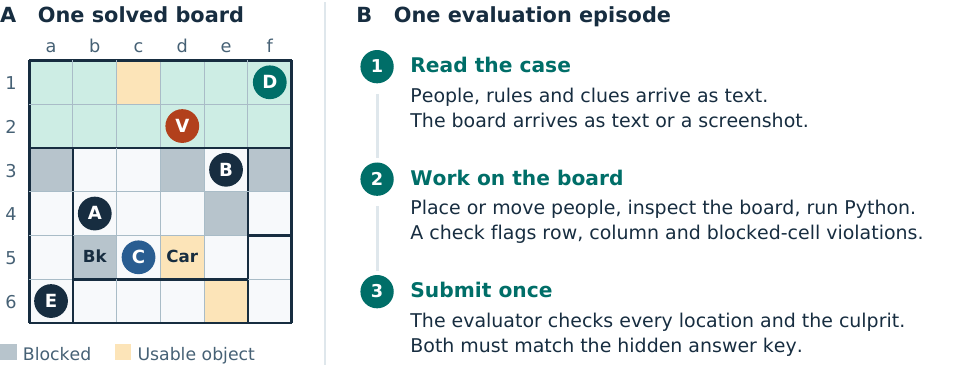}
\caption{A solved example (left) and the agent's task (right). Charlotte (C) must stand at c5, between the bookcase (Bk) at b5 and the car at d5. Dean (D) is the only suspect in the top room with the victim (V). Thick lines mark walls. The example is a generated puzzle outside the test set, shown without its other clues. The agent starts from an unsolved board.}
\label{fig:episode}
\end{figure}

In Manuel Garand's logic game \emph{Murdoku} \citep{garand_murdoku}, players use clues to place suspects and a victim on a floor plan. The culprit is the one suspect who shares the victim's room. In Figure~\ref{fig:episode}, two clues place Charlotte beside a bookcase and beside a car. Only one square touches both objects in the same room. Misreading the location of either object can change where Charlotte belongs.

An agent might misplace Charlotte because it misread the floor plan or encoded a clue incorrectly in Python. It might still name the right culprit. Even a nearly perfect transcription may describe a different puzzle.

MurdokuBench\footnote{\label{fn:code}Benchmark code: \url{https://github.com/cliff003/murdoku-bench}.} is an independent project based on Garand's game. We compare text and screenshot scores on the same 1,000 puzzles and by board size. Does adding a description to the first screenshot help (Section~\ref{sec:add})? With the original clues, does the model's own description still imply the same unique answer (Section~\ref{sec:preservation})?

\section{The benchmark}
\subsection{From a floor plan to a verified puzzle}
A solution places $n$ people, including the victim, on an $n\times n$ board, one in each row and each column. Exactly one suspect must share the victim's room. A square can be empty floor, hold an object that permits standing or be blocked. Rooms can have irregular boundaries. Clues constrain locations, relative positions and room membership. Unless a clue says otherwise, two squares are beside each other if they share an edge and a room.

\lead{Construction.} We use the generator and evaluation environment of Murdoku Lab \citep{murdokulab}. The generator first samples the rooms and their contents. It finds candidate placements, ranks possible clues by how many of these placements they eliminate and adds constraints until a single placement remains. The CP-SAT solver checks uniqueness. On classic boards a separate depth-first search must agree. The generator also records a sequence of deductions leading to the solution.

The formal puzzle is fixed before a language model supplies the setting, following the separation of generation and presentation in VHD-Play \citep{vhdplay}. Qwen3.8-27B, which we also evaluate, receives information about the rooms, objects and cast size. It supplies theme details without seeing the clues or the answer. The renderer draws names from a library and expresses the formal clues in the resulting vocabulary. Both main views share that vocabulary.

\lead{Selection.} We consider candidates in seed order within each size and difficulty group. We exclude a candidate if its content, scene or numbered room map matches an earlier selection or an existing Murdoku Lab puzzle. We cap the frequency of each culprit label. On classic boards, every suspect must also have at least one clue, and the recorded deduction must pass a pacing filter. Selection uses no model solve rates. In the classic set, the recorded deduction sequence contains zero advanced steps for easy puzzles, one or two for medium and three to six for hard. These labels describe a solver's deduction path. An agent may use a different procedure.

\begin{table}[ht]
\centering
\caption{MurdokuBench v2.1 contains 1,060 distinct test puzzles \citep{benchdata}. Size is the side length in cells. All 200 Lite puzzles also appear in the classic set.}
\label{tab:sets}
\small
\wtab{lllr}
\toprule
Set & Size & Sampling rule & Puzzles\\
\midrule
Classic & 6, 7 & 100 each at easy, medium and hard per size & 600\\
 & 8, 9 & 100 each at medium and hard per size & 400\\
Ladder & 10, 12, 14, 16, 20, 24 & 10 per size, no target difficulty band & 60\\
\midrule
Lite (subset) & 6, 7, 8, 9 & First 20 test puzzles in each classic group & 200\\
\bottomrule
\etag
\end{table}

\subsection{What the agent can do}\label{sec:agent}
Both interfaces present the people, rules and clues in text. In the text interface (T), the initial board lists a room and a feature for each square, with separate legends for objects and terrain. The screenshot interface (V) shows the board with Microsoft Fluent emoji at 100 pixels per square (Figure~\ref{fig:styles}).

Agents can place and remove people, mark squares, request the board, keep persistent notes, manage files and run Python with OR-Tools. A board request returns an updated screenshot in V. In T it returns placements, marks and blocked squares but no rooms or objects. A check flags row and column conflicts and people on blocked squares. Agents must verify the clues and the victim's room themselves. Instructions also differ in wording, and V adds a tool to record explanations. Only comparisons within V (Section~\ref{sec:add}) keep these fixed.

Let $P$ and $m$ be the correct placement and culprit, and let $\hat P$ and $\hat m$ be the submitted ones. We score one episode per puzzle, model and condition. A strict solve requires a submission with both parts correct.
\[
  \text{strict solve}=\mathbf{1}\{\text{agent submitted}\;\land\;\hat P=P\;\land\;\hat m=m\}.
\]
Each model response counts as one turn, regardless of how many tools it calls. A rejected call does not end the episode. A classic episode ends at submission or upon reaching 50 turns, four hours or 300,000 generated tokens, whichever comes first. The text-only ladder (Table~\ref{tab:sets}) doubles the token budget to 600,000 and uses a different scene generator and clue repertoire. We report it separately.

\section{What changes when the board is an image?}
Table~\ref{tab:baseline} gives the nine original baselines and a later evaluation of Qwen4. We focus on the three models that solved over 98\% of classic puzzles in text. The gap between T and V reflects the whole interface, including image style, prompt wording, later board observations and tools (Section~\ref{sec:agent}). The table covers open-weight models only, so its screenshot scores should not be read as a ceiling for current systems.

\begin{table}[ht]
\centering
\caption{Strict solves. Classic columns use the same 1,000 puzzles. T only and V only count puzzles solved in exactly one interface. Ladder counts use 60 other puzzles. Dashes mark conditions not run. The dagger marks a tool-call failure.}
\label{tab:baseline}
\small
\wtab{lrrrrr}
\toprule
&\multicolumn{4}{c}{Classic (1,000)} & Ladder (60)\\
\cmidrule(lr){2-5}\cmidrule(l){6-6}
Model & Text (T) & Image (V) & T only & V only & Text\\
\midrule
Qwen3.8-27B & 987 & 650 & 344 & 7 & 35\\
Muse-Glimmer-30B & 987 & 473 & 521 & 7 & 42\\
Qwen4-35B-A3B & 981 & 710 & 282 & 11 & 30\\
\midrule
Qwen3.5-27B & 603 & --- & --- & --- & 8\\
FrogNano-4B & 380 & --- & --- & --- & 0\\
Qwen3.5-9B & 184 & --- & --- & --- & 1\\
Qwen3-VL-4B & 159 & 5 & 154 & 0 & 0\\
Gemma-4-E4B & 43 & 1 & 43 & 1 & 0\\
Qwen3.5-4B & 41 & 4 & 39 & 2 & 0\\
Ministral-3-3B$^\dagger$ & 0 & --- & --- & --- & 0\\
\bottomrule
\etag
\end{table}

Qwen3.8 and Muse each solved 987 puzzles in text. On screenshots, Qwen3.8 led Muse by 17.7 percentage points. Qwen4 solved the most screenshot puzzles and the fewest ladder puzzles of the three. Of the 145 screenshot puzzles that all three missed, 135 were solved by all three in text.

Ministral's zero score is difficult to interpret. We appended the system prompt from its model card. Ministral wrote its tool calls as ordinary text, and the harness recognized just one valid call across 987 classic episodes with results. The other 13 had no result and counted as unsolved.

\begin{figure}[ht]
\centering
\includegraphics[width=\linewidth]{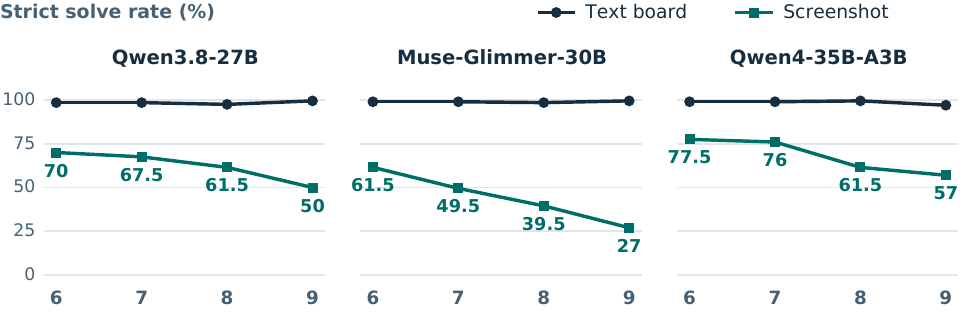}
\caption{Strict solve rates by board size. At each size, all models and both interfaces use the same 100 medium and 100 hard puzzles. We exclude easy puzzles to keep the difficulty mix constant. Labels give screenshot percentages.}
\label{fig:size}
\end{figure}

\lead{Board size.} From $6\times6$ to $9\times9$, screenshot solve rates fell by 20 percentage points for Qwen3.8, 34.5 for Muse and 20.5 for Qwen4 (Figure~\ref{fig:size}). Text solve rates stayed at or above 97.0\%. Board size varies together with the number of people, image resolution and the constraints an agent must track.

\lead{Why require the whole board?} Checking only the culprit in the original screenshot submissions would have credited 188 more episodes for Qwen3.8 and 246 for Muse. In 211 of these 434, the board passed the basic checks and only the named suspect shared the victim's room, but the placement violated a clue.

\section{Adding a description to the initial screenshot}\label{sec:add}
T and V differ in more than the first view of the board (Section~\ref{sec:agent}). To test what an initial description can change, we kept the screenshot, instructions, tools and solving budget of V fixed. We appended text to the first message only. Later board requests still returned images.

\lead{Selection and additions.} After inspecting the baselines, we took all 160 medium and hard Lite puzzles, 20 in each of eight size and difficulty groups. We reused the classic screenshots and all V results, including failures. The reference condition (VT) adds the board description from T. It lists rooms, objects, terrain and openings without revealing placements or the culprit. For Qwen3.8, padding (PAD) matches VT's token count on each puzzle with spaces, line breaks and repeated middle dots.

\lead{Self-transcription (VX).} In a separate call, the same model described the screenshot, given board dimensions and room names but no clues. The benchmark code identifies transcription without reasoning as the preregistered choice. After inspecting probe results, we enabled reasoning instead (Appendix~\ref{app:details}). Objects matched by name took IDs and landmark tags from the original puzzle but kept their transcribed locations. Missing terrain became floor. A fresh episode paired the screenshot with this reconstruction in the reference format.

Reconstruction failed on ten puzzles for Qwen3.8 and seven for Qwen4. We reused the original V outcome in these cases. Six outputs were truncated and eleven described disconnected rooms. We report VX solve rates only for these two models. Under the same output limit, Muse produced 57 usable boards out of 160, with 99 outputs truncated. Its VX runs and several other follow-ups finished after our December 20 cutoff. We have seen their results and will report them in a later version.

\begin{table}[ht]
\centering
\caption{Paired solves on the fixed 160. Each row compares V with one addition. A gain is a V failure solved with the addition. A loss is the reverse. Net changes and pointwise 95\% paired bootstrap intervals are in percentage points (pp).}
\label{tab:effects}
\small
\wtab{llrrrrrr}
\toprule
Model & Addition & V & With text & Gains & Losses & Net (pp) & 95\% interval\\
\midrule
Qwen3.8 & Reference & 90 & 159 & 69 & 0 & $+43.13$ & $[35.63,50.63]$\\
Muse & Reference & 63 & 157 & 94 & 0 & $+58.75$ & $[51.25,66.25]$\\
Qwen4 & Reference & 101 & 154 & 54 & 1 & $+33.13$ & $[25.63,40.63]$\\
\midrule
Qwen3.8 & Padding & 90 & 95 & 28 & 23 & $+3.13$ & $[-5.63,11.88]$\\
Qwen3.8 & Self & 90 & 96 & 24 & 18 & $+3.75$ & $[-3.75,11.25]$\\
Qwen4 & Self & 101 & 97 & 21 & 25 & $-2.50$ & $[-10.63,5.63]$\\
\bottomrule
\etag
\end{table}

\lead{Reference text recovered most failures.} Of the puzzles missed in V, Qwen3.8 solved 69 of 70 in VT, Muse 94 of 97 and Qwen4 54 of 59 (Table~\ref{tab:effects}). Over all 160, mean generated tokens fell by 67--81\%. For Qwen3.8, replacing PAD with VT gave 64 gains and no losses. In T, Qwen3.8 solved 156, Muse 159 and Qwen4 160.

\lead{Self-transcription changed outcomes in both directions.} Qwen3.8 gained 24 solves and lost 18 relative to V. Qwen4 gained 21 and lost 25. Both intervals for the net change included zero. Even counting transcription, mean generated tokens fell by 15\% for Qwen3.8 and 39\% for Qwen4. Qwen3.8's outcome differed from V on 51 puzzles with padding and 42 with self-transcription. Section~\ref{sec:preservation} compares the two puzzle by puzzle.

\lead{How representative are the 160 puzzles?}
On these 160 puzzles, V solve rates trailed the full classic set by 8.75 percentage points for Qwen3.8, 7.93 for Muse and 7.88 for Qwen4. We then drew 42 more at random, 5\% of each size and difficulty group in the remaining 840, without consulting outcomes. Ten of them were easy.

On these 42 puzzles, Qwen3.8 solved 31 in V, 42 in VT and 30 in VX. Muse solved 17 in V and 41 in VT. Each full-set estimate adds the solves on the fixed 160 to 20 times the solves in the sample, which represents the remaining 840. We then subtract the observed V total for all 1,000 puzzles.

The estimated VT gains were 34.9 percentage points for Qwen3.8 (95\% sampling interval $[28.0,34.9]$) and 50.4 for Muse ($[42.1,52.3]$, Appendix~\ref{app:details}). In the sample, Qwen3.8 solved one puzzle fewer in VX than in V. Its estimated VX total was $96+20\times30=696$ against 650 in V, a difference of $+4.6$ points with an interval that includes zero ($[-9.0,15.3]$).

\section{Does the transcription preserve the solution?}\label{sec:preservation}
\begin{figure}[ht]
\centering
\includegraphics[width=.92\linewidth]{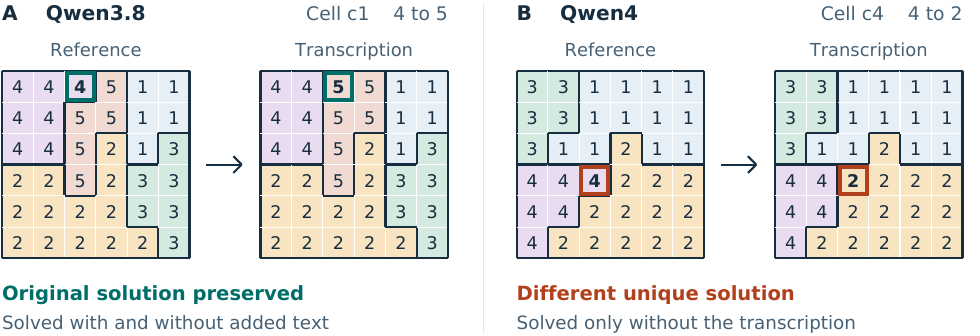}
\caption{Two observed errors on different puzzles, redrawn as room numbers. The outlined cell is the only change in each description. Both puzzles were solved from the screenshot alone, but only A with the transcription added.}
\label{fig:example}
\end{figure}

Each model in Figure~\ref{fig:example} assigned one cell to the wrong room. Counting misread cells gives these errors equal weight. Both reconstructions still had a unique solution. Only one kept the original answer.

\lead{A solver audit.} We keep the people and clues fixed. An exact solver searches each reconstruction until it finds two valid placements or exhausts the possibilities. A board passes the preservation test (\pstar) if it admits only the original placement and that placement still implies the same culprit. We use the answer key for this retrospective test. The agents never see the result.

\begin{figure}[ht]
\centering
\includegraphics[width=.94\linewidth]{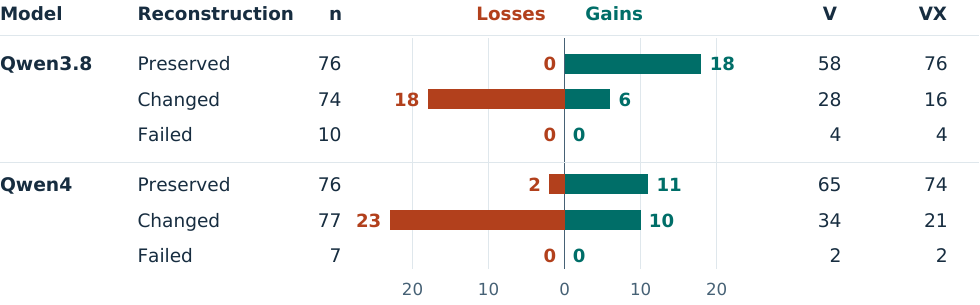}
\caption{Gains and losses from V to VX on 160 puzzles per model, scored against the original answer key. Preserved boards pass \pstar. Changed boards have a different answer, several answers or none. Failed reconstructions reuse V.}
\label{fig:changes}
\end{figure}

Each model preserved the solution on 76 puzzles (Figure~\ref{fig:changes}). Exact matches to the reference text accounted for only 18 of those cases for Qwen3.8 and 14 for Qwen4. Of 303 usable reconstructions, 151 failed the preservation test. These accounted for all 18 Qwen3.8 losses and 23 of 25 Qwen4 losses.

In the separate 42-puzzle sample, Qwen3.8 went from 20 solves in V to 23 in VX on the 23 preserved boards. On the 16 changed boards, it went from ten solves to six. Three reconstructions failed.

\lead{How does self-transcription compare with padding?} Padding matches the length of the reference text but does not describe the board. Qwen3.8's outcome differed between PAD and V on 51 of 160 puzzles. The server batches episodes, so a fixed seed does not guarantee identical runs. We did not repeat V with an identical prompt and cannot estimate how many outcomes would change on a rerun alone. Table~\ref{tab:padding} pairs VX with PAD on each puzzle. On the 150 usable reconstructions, VX added 670 tokens on average and PAD added 674.

\begin{table}[ht]
\centering
\caption{Self-transcription (VX) against padding (PAD) for Qwen3.8 on the fixed 160. The two ``only'' columns count puzzles solved under just one of them. Differences are VX minus PAD in percentage points, with pointwise 95\% paired bootstrap intervals. Failed reconstructions reuse the original V run, so that row compares V with PAD and has no interval.}
\label{tab:padding}
\small
\wtab{lrrrrrrrr}
\toprule
Reconstruction & Puzzles & V & PAD & VX & VX only & PAD only & Diff. (pp) & 95\% interval\\
\midrule
Preserved & 76 & 58 & 58 & 76 & 18 & 0 & $+23.68$ & $[14.47,32.89]$\\
\quad Text differs from reference & 58 & 45 & 45 & 58 & 13 & 0 & $+22.41$ & $[12.07,32.76]$\\
Changed & 74 & 28 & 30 & 16 & 7 & 21 & $-18.92$ & $[-32.43,-5.41]$\\
Failed & 10 & 4 & 7 & 4 & 0 & 3 & $-30.00$ & ---\\
\midrule
All & 160 & 90 & 95 & 96 & 25 & 24 & $+0.63$ & $[-7.50,8.75]$\\
\bottomrule
\etag
\end{table}

On the 76 preserved boards, Qwen3.8 solved 18 puzzles with VX that it missed with PAD. It lost none. Restricting the comparison to the 58 descriptions that differed from the reference gave 13 gains and no losses. On the 74 changed boards, VX gained seven solves and lost 21 relative to PAD.

VX and PAD use the same puzzles within each group. The two groups can still differ in difficulty. With padding, Qwen3.8 solved 76\% of the preserved group and 41\% of the changed group. Difficulty may affect how useful a transcription is, and changed boards may contain more errors of other kinds. We chose this comparison after seeing the outcomes and tested it on one model with one seed. These descriptive differences do not establish that changing the solution caused the losses.

\lead{Would checking for any solution suffice?} A check for unsolvable boards would catch most losses. On the fixed 160, 64 of 150 usable reconstructions for Qwen3.8 and 64 of 153 for Qwen4 had no solution. These boards accounted for all 18 Qwen3.8 losses and 19 of 25 Qwen4 losses relative to V. The check would also flag boards from 12 Qwen3.8 and 16 Qwen4 puzzles solved in VX, where the agent could still see the image.

The check would miss 23 changed but solvable reconstructions, as in Figure~\ref{fig:example}B. Seven still had a unique solution. Of these, four changed the placement, and three kept it but changed the culprit. Across all 23, Qwen3.8 rose from two solves in V to four in VX (ten boards), and Qwen4 fell from seven to five (13 boards).

\lead{Comparing the models on the same puzzle.}
Both models scored higher in V on puzzles where their own transcriptions preserved the solution (Figure~\ref{fig:changes}). A board that is easy to read may also be easy to solve. Since Qwen4 has no padding run, we made an exploratory comparison between models on the same puzzles. Of the 146 puzzles with two usable reconstructions, 53 had one that preserved the solution and one that changed it. On 30 of those 53, both models had succeeded in V or both had failed.

\begin{table}[ht]
\centering
\caption{Puzzles where exactly one model preserved the solution. Which model did so varies by puzzle. The V and VX columns count solves. The last two rows split the 30 puzzles with matching V outcomes.}
\label{tab:matched}
\small
\wtab{lrrrrr}
\toprule
& & \multicolumn{2}{c}{Preserving model} & \multicolumn{2}{c}{Other model}\\
\cmidrule(lr){3-4}\cmidrule(l){5-6}
Subset & Puzzles & V & VX & V & VX\\
\midrule
Different preservation labels & 53 & 36 & 52 & 29 & 21\\
\quad Same V outcome & 30 & 21 & 29 & 21 & 14\\
\qquad Both solved in V & 21 & 21 & 20 & 21 & 12\\
\qquad Neither solved in V & 9 & 0 & 9 & 0 & 2\\
\bottomrule
\etag
\end{table}

On those 30 puzzles the preserving model solved 29 in VX and the other solved 14 (Table~\ref{tab:matched}). Qwen3.8 preserved the solution on 15 of the 30 and solved all 15, compared with five for Qwen4. On the other 15, Qwen4 preserved the solution and solved 14, compared with nine for Qwen3.8.

In 24 of the 30 pairs, the changed board had no solution. In the other six, both boards were solvable. The preserving model solved all six in VX and the other solved three. Six pairs cannot show whether preservation predicts success better than solvability. Matching V outcomes can also hide model-specific strengths.

\section{Related work}
ZebraLogic varies the difficulty of constraint problems \citep{zebra}. VisualPuzzles studies visual reasoning \citep{visualpuzzles}, and CrossWordBench poses crosswords as text or images \citep{crosswordbench}. Work on vision-language models in games distinguishes perception, rule verification and simulation \citep{seeing}. MurdokuBench records the agent's placement and choice of culprit in a single submission. We can therefore check whether the agent named the right culprit despite an incorrect board.

CRISP supplements images with 3D scene graphs \citep{crisp}. Reference graphs improved scores for every model tested with them. Graphs predicted by the models improved some scores and lowered others. The CapGeo experiments compare geometry figures, generated captions and the two together \citep{capgeo}. In one experiment, Vis2State holds the program fixed and edits its input state to preserve or change the answer \citep{vis2state}. In our setting, the changes come from the agent's own description. We check whether it still determines the original answer uniquely and score a fresh attempt with both the description and the image.

\section{Discussion}
A board can put the right suspect alone with the victim and still violate a clue. A transcription can have a unique solution and still change the culprit. Both are reasons to check the placement and the culprit together. The same answer key lets us grade the submission and ask what puzzle the transcription defines. For both Qwen models, net gains on preserved boards and net losses on changed boards partly canceled in the overall V-to-VX comparison. Most losses involved boards with no solution.

We tested open-weight models on one puzzle family with one main rendering and one decoding seed. On the same 200 Lite puzzles, Qwen3.8 solved 123 with Fluent screenshots and 76 with Casebook, the illustrated version reported with the benchmark code (Figure~\ref{fig:styles}). Muse solved 85 and 47, respectively. Casebook also renames people, rooms and objects, so the comparison cannot isolate the contribution of the artwork.

Self-transcription adds a separate model call. We report VX solve rates for two related models, with padding only for Qwen3.8. Structured text may help agents write code, plan or track the board. Our results leave these explanations open. We recommend reporting paired gains and losses alongside the full-board score. An exact solver, when available, can detect a changed answer even in a nearly accurate transcription.

\begingroup
\small\raggedright\interlinepenalty=10000
\bibliographystyle{plainnat}
\bibliography{references}

\begin{thebibliography}{11}
\providecommand{\natexlab}[1]{#1}
\providecommand{\url}[1]{\texttt{#1}}
\expandafter\ifx\csname urlstyle\endcsname\relax
  \providecommand{\doi}[1]{doi: #1}\else
  \providecommand{\doi}{doi: \begingroup \urlstyle{rm}\Url}\fi

\bibitem[{Everywhere Safety}(2026{\natexlab{a}})]{benchdata}
{Everywhere Safety}.
\newblock {Murdoku Bench} v2.1.
\newblock Hugging Face Datasets, 2026{\natexlab{a}}.
\newblock URL
  \url{https://huggingface.co/datasets/EverywhereSafety/murdoku-bench/tree/93baa54a5764dc341f45b048c9e13a200d2695fd}.
\newblock Dataset revision 93baa54a.

\bibitem[{Everywhere Safety}(2026{\natexlab{b}})]{murdokulab}
{Everywhere Safety}.
\newblock {Murdoku Lab}.
\newblock Software, version 0.2.0, revision 52f85f1b, 2026{\natexlab{b}}.
\newblock URL \url{https://everywheresafety.github.io/murdoku/}.

\bibitem[Garand(2020)]{garand_murdoku}
Manuel Garand.
\newblock {Murdoku}.
\newblock Logic puzzle game, 2020.
\newblock URL \url{https://murdoku.com/}.
\newblock Creation year from the designer's
  \href{https://murdoku.com/about}{account}.

\bibitem[Jin et~al.(2026{\natexlab{a}})Jin, He, Lo, Hu, and Rad]{seeing}
Dingyang Jin, Jiawei He, Calvin Lo, Steven Hu, and Ryan Rad.
\newblock {Seeing Without Understanding: Disentangling Perception, Reasoning,
  and Simulation in VLM Gameplay}.
\newblock In \emph{Proceedings of the 43rd International Conference on Machine
  Learning}, volume 306 of \emph{Proceedings of Machine Learning Research},
  pages 53846--53870. PMLR, 2026{\natexlab{a}}.
\newblock URL \url{https://proceedings.mlr.press/v306/jin26a.html}.

\bibitem[Jin et~al.(2026{\natexlab{b}})Jin, Liu, and Qian]{vis2state}
Sheng Jin, Wentao Liu, and Chen Qian.
\newblock {Vis2State: Visual Reasoning through Executable State Abstractions}.
\newblock \emph{arXiv preprint arXiv:2611.07397v1}, 2026{\natexlab{b}}.
\newblock URL \url{https://arxiv.org/abs/2611.07397v1}.

\bibitem[Leng et~al.(2025)Leng, Huang, Huang, Lin, Cohen, Wang, and
  Huang]{crosswordbench}
Jixuan Leng, Chengsong Huang, Langlin Huang, Bill~Yuchen Lin, William Cohen,
  Haohan Wang, and Jiaxin Huang.
\newblock {CrossWordBench: Evaluating the Reasoning Capabilities of LLMs and
  LVLMs with Controllable Puzzle Generation}.
\newblock In \emph{Second Conference on Language Modeling}, 2025.
\newblock \doi{10.52202/087201-0221}.
\newblock URL
  \url{https://proceedings.colm.cc/paper_files/paper/2025/hash/7c1111add09108b059fcde217e79d8ca-Abstract-Conference.html}.

\bibitem[Li et~al.(2026)Li, Qian, Liang, Zheng, An, Sun, Zhang, and
  Zhang]{capgeo}
Yuying Li, Siyi Qian, Hao Liang, Leqi Zheng, Ruichuan An, Linzhuang Sun, Jiajun
  Zhang, and Wentao Zhang.
\newblock {CapGeo-Bench: Decoupling Visual Perception from Reasoning and
  Evaluating Geometric Understanding}.
\newblock In \emph{Findings of the Association for Computational Linguistics:
  EMNLP 2026}, pages 22475--22494. Association for Computational Linguistics,
  2026.
\newblock \doi{10.18653/2026.findings-emnlp.1062}.
\newblock URL \url{https://aclanthology.org/2026.findings-emnlp.1062/}.

\bibitem[Li and Yu(2026)]{crisp}
Zhixing Li and Yinan Yu.
\newblock {From Hallucination to Grounding: Diagnosing Visual Spatial
  Intelligence via CRISP}.
\newblock In \emph{Computer Vision -- ECCV 2026}, volume 17011 of \emph{Lecture
  Notes in Computer Science}, pages 316--333. Springer, 2026.
\newblock \doi{10.1007/978-3-032-37350-2_18}.
\newblock URL
  \url{https://link.springer.com/chapter/10.1007/978-3-032-37350-2_18}.

\bibitem[Lin et~al.(2025)Lin, Le~Bras, Richardson, Sabharwal, Poovendran,
  Clark, and Choi]{zebra}
Bill~Yuchen Lin, Ronan Le~Bras, Kyle Richardson, Ashish Sabharwal, Radha
  Poovendran, Peter Clark, and Yejin Choi.
\newblock {ZebraLogic: On the Scaling Limits of LLMs for Logical Reasoning}.
\newblock In \emph{Proceedings of the 42nd International Conference on Machine
  Learning}, volume 267 of \emph{Proceedings of Machine Learning Research},
  pages 37889--37905. PMLR, 2025.
\newblock URL \url{https://proceedings.mlr.press/v267/lin25i.html}.

\bibitem[Shen et~al.(2026)Shen, Fan, Guo, Tu, Su, Kuang, Zhang, Deng, and
  Liu]{vhdplay}
Xinjie Shen, Wei Fan, Xudong Guo, Jianhong Tu, Yang Su, Chuqiao Kuang, Yinger
  Zhang, Lianghao Deng, and Dayiheng Liu.
\newblock {Verifiable Hidden Dynamics Play: Generating Agentic RL Environments
  from Solved Mechanisms}.
\newblock \emph{arXiv preprint arXiv:2609.27321}, 2026.
\newblock URL \url{https://arxiv.org/abs/2609.27321}.

\bibitem[Song et~al.(2026)Song, Ou, Kong, Li, Neubig, and Yue]{visualpuzzles}
Yueqi Song, Tianyue Ou, Yibo Kong, Zecheng Li, Graham Neubig, and Xiang Yue.
\newblock {VisualPuzzles: Decoupling Multimodal Reasoning Evaluation from
  Domain Knowledge}.
\newblock In \emph{Proceedings of the 43rd International Conference on Machine
  Learning}, volume 306 of \emph{Proceedings of Machine Learning Research},
  pages 114860--114932. PMLR, 2026.
\newblock URL \url{https://proceedings.mlr.press/v306/song26s.html}.

\end{thebibliography}
\endgroup
\clearpage
\appendix
\section{Experimental details}\label{app:details}
\lead{Settings.} The benchmark repository (footnote~\ref{fn:code}) documents the transcription prompt and reconstruction procedure, along with model revisions, sampling settings and context limits for the nine original baselines. It does not yet include our Qwen4 results, added-text runs or padding script. We ran Qwen4-35B-A3B (\texttt{c93e56b8}) on a newer serving stack with Qwen3.8's limits and sampling settings (temperature 1, top-$p$ 0.95, top-$k$ 20). Transcription used the same sampling settings with reasoning enabled and a 16,384-token limit (\texttt{V-on} in the code). Runs used NVIDIA H100, H200, H20 and RTX PRO 6000 Blackwell GPUs. We retried infrastructure failures and counted unresolved cases as unsolved.

\begin{figure}[ht]
\centering
\includegraphics[width=.9\linewidth]{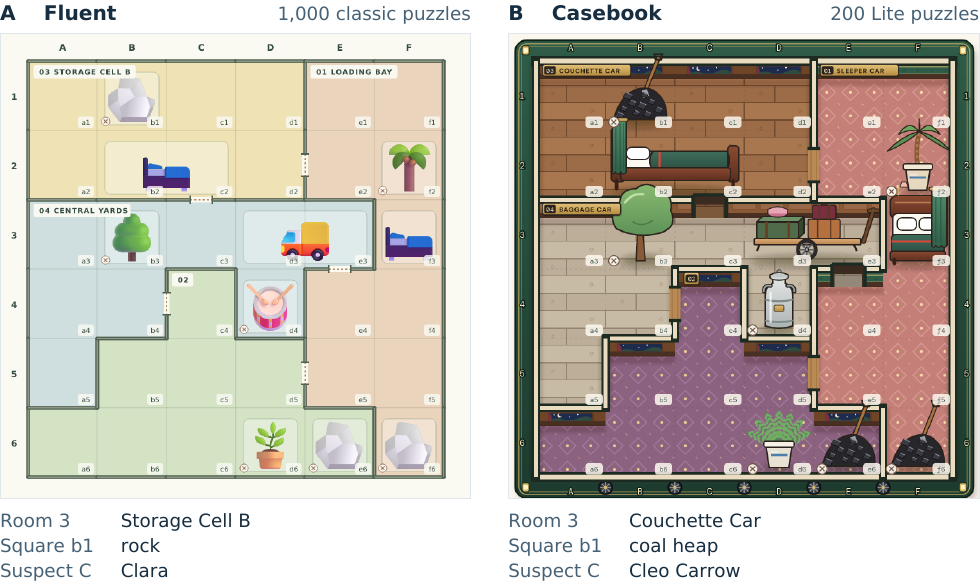}
\caption{One Lite puzzle in both screenshot styles, cropped above the object key. Rooms, walls, object positions and the solution are identical, but the names differ. Suspect names appear only in the text prompt.}
\label{fig:styles}
\end{figure}

\lead{Screenshot styles.} All V results use Fluent (Figure~\ref{fig:styles}A), a flat floor plan with emoji for objects and the same names as the text interface. Casebook (Figure~\ref{fig:styles}B) is an illustrated three-quarter view, so walls show their faces and tall objects rise into the square above. Its names come from one of eight prepared settings, here a train. In both, squares carry coordinates, crosses mark blocked squares and a key below names the objects.

\lead{Intervals.} Our original comparisons tested VT against V for Qwen3.8 and Muse. All other conditions and the solver audit were follow-ups. For Table~\ref{tab:effects} and the last row of Table~\ref{tab:padding}, we used a paired bootstrap stratified by size and difficulty. The other intervals in Table~\ref{tab:padding} resample pairs within the group shown. The full-set intervals in Section~\ref{sec:add} invert a conservative tail bound for the stratified hypergeometric distribution. No interval accounts for decoding variability or for comparisons chosen after seeing the outcomes.

\lead{Materials and AI use.} Figure~\ref{fig:example} adapts classic test puzzles \texttt{791f5bdcdc6f399c} and \texttt{6fa5643bec665329} from MurdokuBench \citep{benchdata}. Figure~\ref{fig:styles} crops the published screenshots of puzzle \texttt{13f936a8f39f3a1f}. These materials and the benchmark results retain their source attribution under \href{https://creativecommons.org/licenses/by-sa/4.0/}{CC BY-SA 4.0}. The \href{https://github.com/microsoft/fluentui-emoji}{Fluent emoji} are by Microsoft, under the \href{https://huggingface.co/datasets/EverywhereSafety/murdoku-bench/blob/93baa54a5764dc341f45b048c9e13a200d2695fd/LICENSE-Fluent.txt}{MIT License}. AI assistants helped write benchmark and experiment code, run experiments, propose and code analyses, review literature, draft and edit text, and prepare figures.

\end{document}